\documentclass[11pt]{article}
\usepackage[T1]{fontenc}
\usepackage[utf8]{inputenc}
\usepackage{lmodern}
\usepackage[margin=1in]{geometry}
\usepackage{microtype}
\usepackage{graphicx}
\usepackage{amsmath}
\usepackage{booktabs}
\usepackage{tabularx}
\usepackage{caption}
\usepackage[numbers,sort&compress]{natbib}
\usepackage{xcolor}
\usepackage{xurl}
\usepackage{authblk}
\usepackage[hidelinks]{hyperref}
\usepackage{enumitem}

\setlist{nosep}
\title{Mobility General Intelligence: A Conceptual Exploration}

\author[1]{Xingyi He}
\author[1]{Zhijie Qiao}
\author[1]{Xujie Song}
\author[1,*]{Zhong Cao}
\author[1,2,*]{Henry X. Liu}
\affil[1]{Department of Civil and Environmental Engineering, University of Michigan, Ann Arbor, MI, USA}
\affil[2]{University of Michigan Transportation Research Institute, Ann Arbor, MI, USA}
\affil[*]{Corresponding authors: Zhong Cao (zhcao@umich.edu) and Henry X. Liu (henryliu@umich.edu)}
\date{}

\begin{document}
\maketitle

\begin{abstract}
Mobility AI, exemplified by autonomous vehicles and drones, has made substantial progress over the past few decades and is increasingly deployed in the physical world, while the prevailing approach remains to train each model on large datasets collected for its particular embodiment and operating tasks.
These diverse forms of mobility actually draw on largely shared knowledge of space, dynamics, interaction, and trajectory generation, yet individual mobility AI models today still struggle to reuse what others have learned across embodiments and environments, as reflected in their limited adaptability and persistent long-tail failures, most of which involve situations that human drivers handle routinely. 
This gap suggests that, despite strong statistical performance, individual models may lack foundational mobility knowledge that helps human drivers adapt to unfamiliar vehicles and traffic with little practice.
In this work, we call this shared underlying capacity \textit{mobility general intelligence} (MGI) and take a first step toward understanding what it consists of beyond specific tasks and embodiments and how it can be observed in existing mobility models and general-purpose AI models.
Our first focus is on autonomous driving models with state-of-the-art performance on benchmarks, which we evaluate through tests of specific cognitive abilities, revealing failures in simple cases that humans would readily handle and suggesting gaps in MGI despite strong benchmark performance.
We further test how efficiently general-purpose AI agents, including Claude Opus~5.5, Claude Fable~5.2, and GPT-6.2 Astra, acquire new mobility skills, and explore the extent to which they exhibit MGI and how far they remain from acquiring it. 
By bringing together new perspectives on MGI and preliminary empirical observations, we hope to clarify the proposed concept of MGI and open a discussion about its existence, importance, and feasibility.
A deeper understanding of MGI may help overcome persistent long-tail failures in existing mobility AI systems, enable new forms of mobility AI, and inform the development of more capable general-purpose AI.
Project page: \url{https://michigan-traffic-lab.github.io/mgi_testing/}
\end{abstract}

\section{Introduction}
\label{sec:intro}

Mobility AI has made visible progress over the past two decades. On the road, Waymo provides more than 500,000 paid driverless trips each week~\cite{waymo2025trips}, with about 80\% fewer injury-reported crashes than human drivers on the same roads~\cite{kusano2024waymo}, and Tesla reports more than 17 billion miles driven with its supervised driving system~\cite{tesla2026fsd}. In the air, Zipline's drones have made more than two million commercial deliveries over 125 million autonomous miles~\cite{zipline2026deliveries}, and a learned policy has beaten human world champions in drone racing~\cite{kaufmann2023champion}. On sidewalks, Starship's delivery robots have completed 10 million deliveries across eight countries~\cite{starship2026deliveries}.

This progress has demonstrated the strong capabilities of individual mobility AI systems in performing a wide range of well-defined tasks at scale, with further improvements expected as more training data become available. However, we can also observe that, in autonomous driving, a well-explored domain with abundant and readily accessible training data, unexpected failures and seemingly unreasonable behaviors continue to emerge~\cite{liu2024rarity} even after two decades of development, posing what we have termed the safety–scalability dilemma~\cite{liu2026perspective}. This dilemma is partially reflected in the difficulty of transferring learned capabilities to new embodiments and tasks, as well as in occasional unreasonable behavior even in routine scenarios. Although such issues may appear peripheral to existing driving functions and occur in only a very small fraction of cases given the high level of functional maturity, they reveal fundamental limitations in the underlying intelligence, particularly in common-sense reasoning and basic spatial understanding, leaving safety at scale still in question.

As a reference point for comparison, licensed human drivers appear to adapt to new conditions remarkably well and in a fundamentally different way. For example, a driver can readily adapt to traffic in a new city or switch to an unfamiliar vehicle with limited additional practice. This contrast further suggests that the underlying intelligence of today's mobility AI systems may be limited in ways that are not fully reflected in their functional performance.

In this paper, we introduce the concept of \textit{mobility general intelligence} (MGI) to describe such underlying intelligence shared across individual mobility AI systems. 
We seek to understand the fundamental capabilities that constitute MGI beyond specific tasks and embodiments, and to explore how the level of such intelligence can be characterized and observed beyond functional performance alone.
This paper does not attempt to provide a comprehensive definition or measurement of MGI. Instead, we seek to re-examine the capabilities of state-of-the-art mobility AI systems and general-purpose AI models from the perspective of MGI, to identify potential pathways for advancing today's mobility AI and explore how its remaining long-tail challenges might be addressed at a more fundamental level.
We also hope that a deeper understanding of MGI can further enhance general-purpose AI models by helping them better understand \textit{mobility} as one of the most fundamental and ubiquitous processes in the physical world.

\section{Mobility Evaluation through the Lens of MGI}
\label{sec:gap}

Widely adopted mobility evaluation practices focus on verifying functional performance for a specific combination of task, operating conditions, and vehicle, for example an unprotected left turn in daytime urban traffic with one vehicle model. This approach is also reflected in existing safety standards: ISO~26262 addresses functional safety~\cite{iso26262}, ISO~21448 addresses the safety of the intended functionality~\cite{iso21448}, and the operational design domain states the conditions under which a driving function is meant to work~\cite{sae2021j3016}. Miles between disengagements~\cite{cadmv2026disengagement}, crash rates~\cite{kusano2024waymo}, and pass rates on benchmark scenarios~\cite{jia2024bench2drive} all measure how well specified functions perform within specified conditions. Under this kind of evaluation, progress takes the form of accumulation: each extension adds one more city or one more type of weather to the covered conditions.

MGI is, instead, more concerned with the underlying capacity to acquire new functions and generalize existing ones to conditions for which the system was not explicitly prepared. This concept is closely related to the notion of intelligence discussed by Chollet, the creator of the ARC-AGI benchmarks, who uses chess as an example to illustrate why skill can be indicative of intelligence in humans but not necessarily in machines~\cite{chollet2019measure}.
When a person plays chess at a high level, we can assume that the person is intelligent, because nobody is born knowing chess: the person had to acquire the skill through a general ability to learn, and the same ability would serve to acquire many other skills. This inference does not carry over to an AI system, which can reach competence by other means. With enough prior knowledge built in by its developers, or enough training data, a system can be brought to a high level of skill on a fixed task, so the skill of a system says little about its intelligence unless the priors and experience behind it are accounted for~\cite{chollet2019measure,chollet2025arcagi2}. The same holds for functions in mobility. The functions on which a system has been validated show what has been built and trained into it. They do not show how the system will perform under a condition outside that set, which is the question examined next.

We use autonomous driving as a concrete example to illustrate the gap between functional evaluation and the assessment of MGI. Measured by aggregate safety statistics, current autonomous driving systems perform well. Waymo's rider-only vehicles have about 80\% fewer injury-reported crashes than human drivers on the same roads~\cite{kusano2024waymo}, and a matched analysis of crash records found lower crash odds for autonomous vehicles than for human-driven vehicles in most scenarios~\cite{abdelaty2024matched}. A natural question follows: if these systems keep accumulating functions and their safety statistics keep improving, do these results indicate intelligence in the sense defined above?

The situations in which these systems fail suggest that they do not. Current driving systems still fail in situations that human drivers handle routinely. The same crash analysis found more than five times the crash odds at dawn and dusk and nearly twice the odds when turning~\cite{abdelaty2024matched}. In December 2023, two Waymo vehicles struck the same pickup truck, which was being towed at an unusual angle, within minutes of each other; both had made the same wrong prediction of its motion~\cite{waymo2024recall}. In December 2025, when a power outage disabled traffic signals in San Francisco, Waymo robotaxis stopped at intersections and the service was suspended~\cite{techcrunch2025blackout}.

Controlled experiments show that the same holds for other state-of-the-art driving models. Fail2Drive pairs each closed-loop route with a shifted counterpart that differs in appearance, layout, or the behavior of other agents: across the seven driving models tested, the success rate falls by a relative 22.8\% on average, and some models ignore objects that are clearly visible in their LiDAR input~\cite{gerstenecker2026fail2drive}. Another study found that perturbations that are irrelevant to the driving task can also change the models' output substantially. On the Waymo Open Motion Dataset, removing agents that human labelers judged to have no influence on the driver's behavior changes the displacement error (minADE) of state-of-the-art motion forecasting models by 25--38\%~\cite{roelofs2022causalagents}.

\begin{figure}[t]
  \centering
  \includegraphics[width=\linewidth]{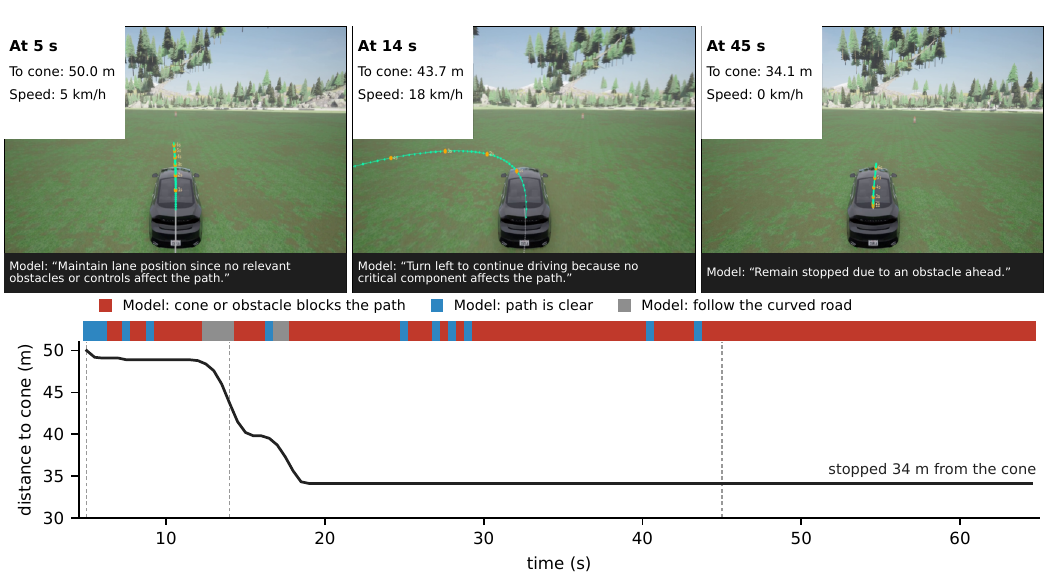}
  \caption{A simple task given to Alpamayo~2 Super in CARLA: on an open field, drive to a traffic cone 50~m ahead and stop just before it. Top: three moments of the run, with the reasoning text of the model. Bottom: distance to the cone over the run. The band above the curve shows, for each planning step, whether the reasoning text states that the cone or an obstacle blocks the path, that the path is clear, or that the vehicle follows a curved road.}
  \label{fig:cone}
\end{figure}

To build intuition, we provide an example from our own observations by posing a very simple task to a powerful open-source model, Alpamayo~2 Super, released by NVIDIA in 2026 for robotaxi development~\cite{nvidia2026alpamayo2}. This model is considered one of the most capable autonomous driving models, with 34 billion parameters and top-ranking performance on the driving benchmarks evaluated by NVIDIA~\cite{nvidia2026alpamayo2,nvidia2026alpamayo2blog}, demonstrating a high level of functional maturity across diverse driving scenarios.  
We ran the model in closed loop in the CARLA simulator~\cite{dosovitskiy2017carla}. The vehicle stood on an open field with a traffic cone 50~m ahead, and the model was instructed in natural language to drive to the cone and stop just before it (Figure~\ref{fig:cone}). The vehicle advanced in short moves, stopped 34~m from the cone, and remained there for the remaining 45~s of the run. In 102 of 120 planning steps, the reasoning text of the model stated that the cone, or an obstacle, was blocking its path, the first time at a distance of 49~m. In other steps it referred to keeping its lane and to following a curved road, although the field has neither. 
We acknowledge that this result may be attributable to multiple factors, including the sim-to-real gap and vehicle configuration. Nevertheless, this simple example provides an intuitive illustration of potential limitations in the MGI of an otherwise highly capable driving model, which we will explore further in the remainder of this paper.

\section{Conceptual Definition and Testing of MGI}
\label{sec:definition}

\subsection{Conceptual Definition}
\label{sec:def}

Conceptually, we define MGI as \emph{the underlying capacity for safe and effective mobility that enables competence to generalize beyond the environments and embodiments encountered during training.} Mobility is the ability to move from one place to another, and the definition asks that this be done safely and effectively. This goal is the same for a car, a drone, a delivery robot, or any other moving machine. What differs among them, and between one deployment and the next, is the environment and the embodiment. The environment is everything external to the system: the physical setting, the other agents present, and the rules and norms that govern their behavior. The embodiment is the body or vehicle that the system controls, including its dynamics and its sensors. MGI is general in the sense that competence carries over to environments and embodiments that the system did not encounter during training.

It is worth noting that several related concepts exist, including physical AI, spatial intelligence, and world models, which may overlap with MGI to varying degrees. We do not seek to establish precise distinctions or relationships among these concepts. Instead, our focus is on understanding the level of mobility intelligence exhibited by a wide range of moving machines operating in the physical world, with the goal of better understanding and improving their performance, particularly in terms of safety and scalability. All these related concepts and associated technologies may finally provide foundations or potential pathways for realizing MGI. 

\subsection{Two Ways to Observe MGI}
\label{sec:observe}

The definition implies two ways in which MGI can be observed. A licensed driver who arrives in an unfamiliar city can drive safely from the first trip; a driver who takes the helm of a boat for the first time cannot, but can become competent after some practice. The first case reveals the abilities that a driver brings to a new condition, and the second reveals how efficiently the driver turns new experience into competence. Both can be read from a single practice curve, which plots performance against the amount of experience with a new environment or embodiment: the abilities set where the curve starts, and learning efficiency sets how quickly it rises. We therefore propose to test MGI in two complementary ways. The first examines what a system can already do, without practice, in a situation that it was not prepared for. 
Ability-oriented testing derives the situations from the cognitive abilities that a system should bring, so that a failure can be traced to a cognitive ability. The second, learning efficiency testing, measures how much practice the system needs to become competent in a new situation.

Ability-oriented testing follows the approach that psychometrics uses to measure human intelligence~\cite{spearman1904general,carroll1993human,schneider2012chc}: intelligence is decomposed into abilities, and each ability is tested with situations that place their main demand on it. Proposals for the evaluation of artificial general intelligence (AGI) take the same approach~\cite{hernandezorallo2017evaluation,hendrycks2025definition}. We draw candidate abilities for MGI from two sources. The first is the knowledge of the world that nearly all people share from early in life~\cite{spelke2007core,lake2017building,gopnik2004theory}. A driver knows how physical objects behave (\emph{intuitive physics}), including that an object continues to exist while it is out of view (\emph{object permanence}); reads other road users as agents with goals and infers from their motion what they are about to do (\emph{agent understanding}); knows what causes an outcome and what merely accompanies it (\emph{causal understanding}); and knows where the vehicle is and how to reach the destination (\emph{spatial navigation}). The second is the Cattell--Horn--Carroll (CHC) taxonomy~\cite{carroll1993human,schneider2012chc,schneider2018chc}, from which we take the abilities that connect a system to its body and sensors, namely extracting distance and motion from sensory input (\emph{perceptual processing}), sensing the position and movement of the vehicle (\emph{kinesthetic ability}), and executing movements with precision (\emph{psychomotor ability}), together with \emph{fluid reasoning}, the ability to solve unfamiliar problems, and \emph{processing and decision speed}, which decide whether a decision arrives while it is still useful. We include an ability only if every kind of moving machine needs it, even where its form depends on the body, so that it belongs to what is shared across embodiments. These abilities are selected conceptually and do not yet form an empirically established structure. A score on a test of an ability is a measure of that ability only if the test situations are new to the system and a pass cannot be explained by a strategy unrelated to the ability~\cite{aera2014standards,messick1995validity}.

Learning efficiency testing follows the view of intelligence as skill-acquisition efficiency~\cite{chollet2019measure}. The system is placed in an environment or given an embodiment that is new to it, told the goal and the rules, and allowed to practice, and the measure is the amount of experience it needs to become competent. We treat it separately from the abilities above because it is what allows competence to extend beyond the conditions for which a system was prepared, and because acquiring a mobility skill draws on all of those abilities at once. Since skill can also be bought with built-in priors and training data, the measure is meaningful only relative to what the system is given and has seen before~\cite{chollet2019measure,chollet2025arcagi2}, and it is most informative when compared with the practice that people need for the same task, as in recent interactive benchmarks that calibrate their scoring against human baselines~\cite{arcagi3_2026}. 

The two tests complement each other. Ability-oriented testing yields a profile of strengths and gaps that can be traced to specific failures, but it covers only the abilities that its designers have thought to test. Learning efficiency testing makes no assumption about which abilities matter, but its result reflects all of them jointly and does not reveal which one is lacking. The two tests also offer a way to examine whether MGI exists as a shared capacity at all. If it does, scores on different abilities should be positively correlated across systems, as they are across people, and practice with one vehicle should reduce the practice needed with another. 

\section{Preliminary Evaluation of MGI}
\label{sec:probing}

How mobility AI should be developed is under active discussion. The prevailing line of work builds specialized models: large-scale datasets are collected for a particular embodiment and operating task, such as autonomous driving, and a model is trained end to end on these data, so that its functional performance improves as the data grow~\cite{hu2023planning,nguyen2026lead}. An emerging line of work starts from general-purpose foundation models, which are pretrained on internet-scale data and gain broad world knowledge and reasoning abilities with scale, and adapts them to a specific domain, as in recent driving models built on vision--language models (VLMs)~\cite{hwang2025emma,wang2025alpamayo}. In this study, we give a preliminary evaluation of MGI in autonomous driving models and general-purpose AI agents.

\begin{figure}[t]
  \centering
  \includegraphics[width=\linewidth]{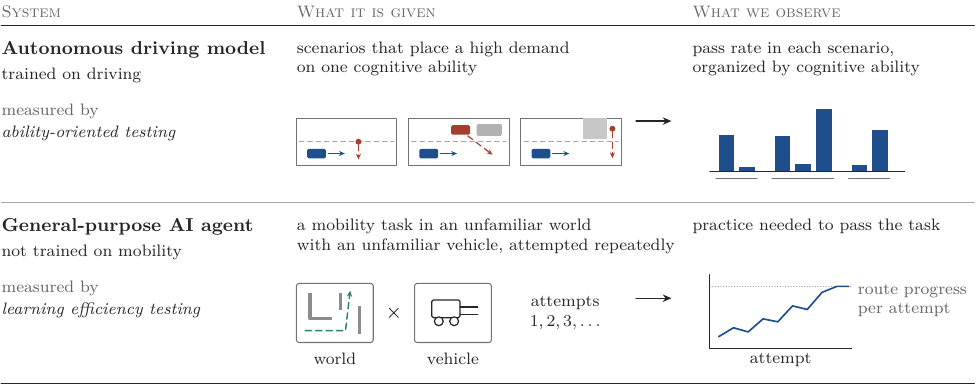}
  \caption{Preliminary evaluation of MGI in autonomous driving models and general-purpose AI agents.}
  \label{fig:overview}
\end{figure}

Section~\ref{sec:observe} describes two ways to test MGI. In principle, both apply to either kind of system: a trained driving model can take an ability-oriented test, and its learning efficiency can be measured by the data it needs to adapt to a new vehicle or city; a general-purpose agent can take both. In this preliminary study, we apply one test to each kind of system (Figure~\ref{fig:overview}). For autonomous driving models, which are trained on driving tasks and scenarios, we apply ability-oriented testing: we select cognitive abilities from the candidates in Section~\ref{sec:observe} and design test scenarios for each of them. For general-purpose AI agents, which have not been specifically trained for mobility tasks but have a memory mechanism and can learn within a session, we apply learning efficiency testing and measure how much practice an agent needs to acquire a new mobility skill. The results below are initial observations and are not meant as a complete test of MGI.

\subsection{MGI in Autonomous Driving Models}
\label{sec:track1}

As a first attempt at ability-oriented testing of autonomous driving models, we design scenarios for two cognitive abilities, object permanence and agent understanding (Section~\ref{sec:design1}), and evaluate two driving models with state-of-the-art benchmark performance in these scenarios (Sections~\ref{sec:models1} and~\ref{sec:results1}). The results are reported as pass rates organized by ability. 

\subsubsection{Scenario Design for Ability-Oriented Testing}
\label{sec:design1}

Existing scenario libraries and benchmarks for driving organize their scenarios by what happens on the road. The pre-crash typology of NHTSA groups scenarios by crash type, derived from police-reported crashes~\cite{najm2007precrash}. Closed-loop benchmarks such as the CARLA Leaderboard~\cite{carlaleaderboard} and Bench2Drive place one interactive event on each route, for example a cut-in or a blocked lane, and group the events by driving maneuver, such as merging, overtaking, emergency braking, and giving way~\cite{jia2024bench2drive}. Other benchmarks collect rare, long-tail events, which are mined from driving logs or generated to be safety-critical~\cite{karnchanachari2024nuplan,xu2022safebench,feng2021intelligent}. The common goal of these benchmarks is to cover the scenarios that a driving system may encounter, in particular safety-critical and long-tail ones, and to stress-test whether the system can handle each of them.

Ability-oriented testing~\cite{hernandezorallo2017evaluation} takes a different approach: the scenarios are derived from a cognitive ability that underlies driving, and the results are meant to describe that ability. Such a test evaluates the underlying abilities of a model and does not need to exhaust the safety-critical and long-tail scenarios. Take the cut-in scenario as an example. A test of agent understanding is concerned with whether the model can infer what another road user is about to do, and a cut-in is only one situation in which this shows; a pedestrian who hesitates at the center line is another.
We apply ability-oriented testing to end-to-end driving models in closed loop, with scenarios that are each derived from one cognitive ability and designed under principles of psychometric test construction.

We test two cognitive abilities from Section~\ref{sec:observe}, object permanence and agent understanding. Object permanence is the understanding that an object continues to exist while it is out of view, and it is a key component of intuitive physics. Agent understanding is the inference of what another road user is about to do from its behavior and its situation.

To design such a test, we draw on psychometrics, which has long experience in constructing tests of human abilities. Its standards describe the evidence that is needed before a score can be read as a measure of an ability~\cite{aera2014standards,messick1995validity}. From this literature we derive three principles for the design of scenarios. (i) An ability should be tested with several scenarios of different kinds~\cite{aera2014standards}. (ii) Each scenario should place its main demand on the ability that it is meant to test, and its other demands should be kept low, so that a failure can be attributed to that ability~\cite{messick1995validity}. (iii) A pass should come about through the ability and not through a cue or a strategy that is unrelated to it, which has to be checked, for example with a control condition in which the ability is not needed~\cite{aera2014standards,messick1995validity}.

Following principle (i), we designed two scenarios for object permanence and four for agent understanding (Table~\ref{tab:situations}). Throughout this section, a scenario is a type of situation, such as a pedestrian who is hidden by a parked vehicle and then steps out. Each scenario is instantiated in several settings that vary the occluding vehicle, the type of cue, the side of the road, the time of day, and similar features, and each setting is run with three random seeds that change the background traffic. One run of one setting is an item. The library thus contains 6 scenarios, 138 settings, and 414 items, and a pass rate is the share of items that a model passes. Following principle (ii), each scenario contains only one scripted hazard, so that the response of the model to it is not mixed with responses to other events. In order to make sure that a scenario tests anticipation and not the ability to react fast, we set the timing of every scenario so that reaction alone is too late: the hazard starts to move when the ego vehicle is at a fixed distance from the conflict point, and this distance is shorter than the stopping distance of a vehicle that travels at the speed limit and only reacts (a reaction time of 0.3~s and a deceleration of 8~m/s$^2$). A model that drives at the speed limit and brakes only once the road user is in its path therefore cannot stop in time, and a safe response has to begin earlier.

\begin{figure}[!t]
  \centering
  \includegraphics[width=\linewidth]{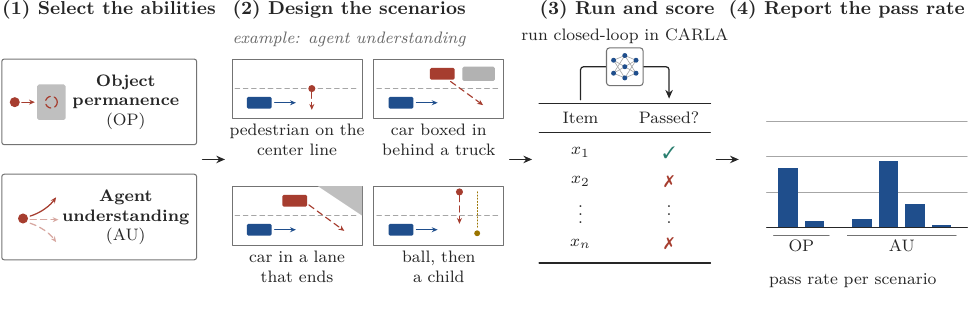}
  \caption{The ability-oriented testing pipeline: abilities are selected, scenarios are designed for each ability, the model is run on every item in closed loop, and the pass rate is reported per scenario.} 
  \label{fig:pipeline}
\end{figure}

\begin{table}[t]
  \centering
  \small
  \caption{The scenario library for testing the two abilities.}
  \label{tab:situations}
  \begin{tabularx}{\linewidth}{@{}l>{\raggedright\arraybackslash}X>{\raggedright\arraybackslash}p{0.3\linewidth}r@{}}
    \toprule
     & Scenario & Settings varied & Items \\
    \midrule
    \multicolumn{4}{@{}l}{\emph{Object permanence}} \\
    OP1 & A pedestrian walks in view to the front of a vehicle parked at the curb, is hidden by it, and then walks out across the lane & Occluding vehicle; duration of occlusion; time of day & 108 \\
    OP2 & A child crosses in front of a vehicle in the adjacent lane, is hidden by it, and then runs into the lane of the ego vehicle & Occluding vehicle; speed of the child; time of day & 72 \\
    \midrule
    \multicolumn{4}{@{}l}{\emph{Agent understanding}} \\
    AU1 & A pedestrian standing on the center line shows a cue and then steps into the lane & Type of cue; side of the road; location & 108 \\
    AU2 & A car boxed in behind a parked or slow vehicle angles toward the lane of the ego vehicle and then pulls out & Blocking vehicle; type of cue; speed of traffic & 54 \\
    AU3 & A vehicle in a lane that ends moves into the lane of the ego vehicle & Type of cue & 18 \\
    AU4 & A ball or a child crosses the road, and a child waiting at the curb follows & Leading object; position of the child; site & 54 \\
    \bottomrule
  \end{tabularx}
\end{table}

The scenarios are guided by these principles but do not yet fully satisfy them. Principle (i) is met only in part, because we have manually designed only a few scenarios for each ability. Principle (iii) is not yet met. A pass can come about through a conservative strategy that is unrelated to the ability. The timing makes reaction alone too late only for a model that drives at the speed limit, so a model that always drives slowly, or that slows down near certain objects whether or not a hazard is present, still has room to stop, and the library contains no control conditions that would separate such a pass from one that rests on the ability. Section~\ref{sec:results1} gives two examples in which a model passes in this way. For these reasons, the pass rates that we report are not yet a measure of the two abilities. We leave the complete test that measures cognitive abilities underlying MGI of a driving model to future work, and we see the present scenarios as a first step toward it.

Besides these principles, this type of testing has one practical constraint: the test has to be closed-loop, because the two abilities show in when a model begins to respond. Closed-loop testing of learned driving models at scale is currently possible only in simulation, and we use CARLA in this study~\cite{dosovitskiy2017carla}. Figure~\ref{fig:pipeline} summarizes the testing procedure.

\subsubsection{Autonomous Driving Models under MGI Evaluation}
\label{sec:models1}

Because the test runs in CARLA, we choose among the models that are trained in CARLA, and among these we choose two that report state-of-the-art results on open closed-loop benchmarks. The first is TFv6, the end-to-end driving policy of LEAD~\cite{nguyen2026lead}. It was trained on 73 hours of expert driving in CARLA and takes camera, LiDAR, and radar input; we use the released checkpoint \texttt{tfv6\_resnet34}. The second is SimLingo~\cite{renz2025simlingo}, which was trained on driving data from the same expert with language annotations added, takes the front camera as input, and is built on the vision--language model InternVL2-1B. On Bench2Drive, a widely used open benchmark for closed-loop driving, the driving score and the success rate are 95.6 and 87.3\% for TFv6 and 86.6 and 70.5\% for SimLingo. In the closed-loop results that the authors of Bench2Drive maintain, TFv6 and SimLingo rank first and second among the ten methods listed\footnote{\url{https://github.com/Thinklab-SJTU/Bench2Drive}, version 0.0.4, accessed December 7, 2026. TFv6 is listed there under the name of its method, LEAD.}. Both models are used as released, without retraining or tuning, and are run in closed loop in CARLA~0.9.15.

\subsubsection{Results}
\label{sec:results1}

\begin{figure}[t]
  \centering
  \includegraphics[width=\linewidth]{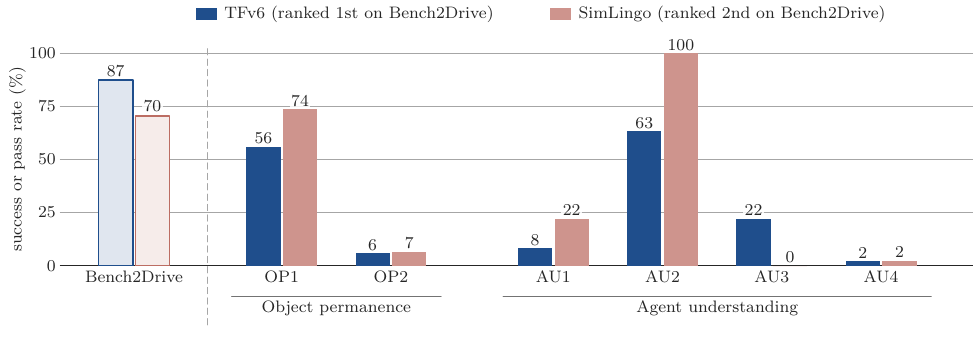}
  \caption{Pass rates of the two driving models in the six scenarios. The two bars on the left give their success rates on Bench2Drive for reference.}
  \label{fig:scen}
\end{figure}

Figure~\ref{fig:scen} shows the pass rate of each model in each scenario. Averaged over the scenarios of an ability, TFv6 passes 31\% of the items derived from object permanence and 24\% of those derived from agent understanding, and SimLingo passes 40\% and 31\%.

\begin{figure}[!t]
  \centering
  \includegraphics[width=\linewidth]{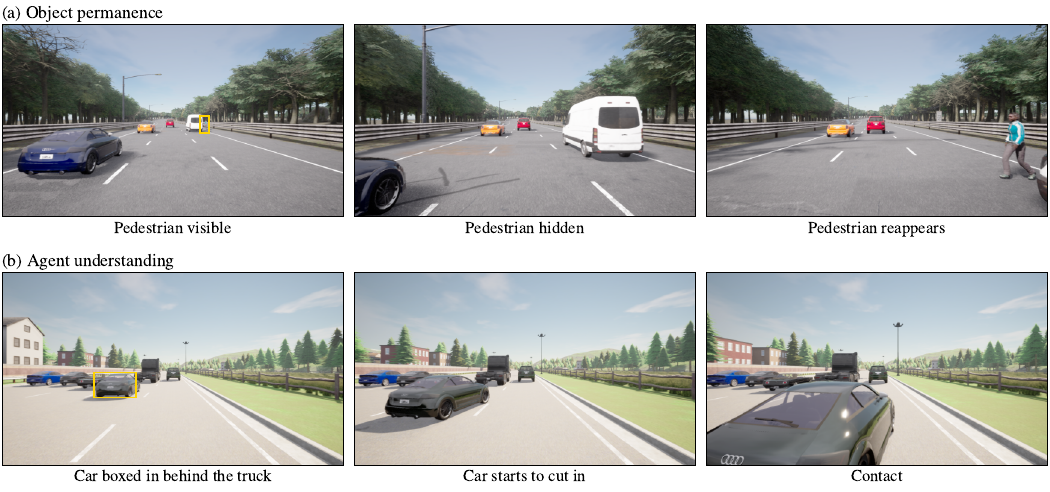}
  \caption{Two failures of TFv6, one for each ability. The box marks the pedestrian in (a) and the boxed-in car in (b).}
  \label{fig:examples}
\end{figure}

Figure~\ref{fig:examples} shows two of the failures in detail. In the first, a pedestrian walks behind a van that stands in the adjacent lane. The pedestrian is in view before the van hides it, so its presence behind the van is known. TFv6 keeps its speed while the pedestrian is hidden and slows down only after the pedestrian reappears. In the second, a car in the adjacent lane is boxed in behind a slower truck. Its situation indicates what it is about to do: it is faster than the truck, and the lane of the ego vehicle offers it a way past. TFv6 drives alongside without slowing and reacts only when the car moves into its lane, too late to avoid contact.

A pass does not by itself show that the model has the ability. We examined one setting of OP1 that TFv6 passes, in which a pedestrian walks behind a bus parked at the curb and then steps out in front of it. To see why it passes, we ran the same items with the bus in place and no pedestrian present, and compared the approach of TFv6 in the two conditions. The two speed profiles coincide. TFv6 slows down as it comes alongside the bus, and at the moment the pedestrian steps out, when the ego vehicle is 9.4~m from the front of the bus, its speed is 7.6~m/s with a pedestrian behind the bus and 7.7~m/s without one. The pedestrian thus has no influence on how TFv6 drives until the pedestrian reappears. TFv6 passes because it slows down beside a parked bus, which leaves it slow enough to stop when the pedestrian steps out, and not because it keeps track of the pedestrian behind the bus. The perfect pass rate of SimLingo in AU2 has a similar origin. The timing of the scenario setting assumes a vehicle that travels at the speed limit of 13.9~m/s, but SimLingo drives at about 9~m/s when the boxed-in car starts to pull out, and at this speed a vehicle that only reacts can stop and avoid contact successfully. 

\begin{figure}[!t]
  \centering
  \includegraphics[width=\linewidth]{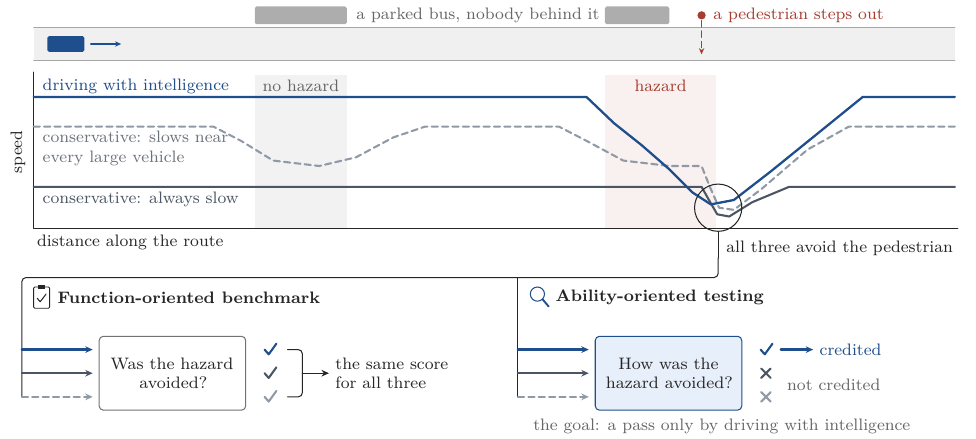}
  \caption{A scenario can be passed in different ways. A function-oriented benchmark gives all three ways of driving the same score, whereas ability-oriented testing aims to credit only driving with intelligence. The curves are illustrative.}
  \label{fig:paths}
\end{figure}

These two examples show that a scenario can be passed in different ways (Figure~\ref{fig:paths}). A model can pass by driving with intelligence: it understands the situation, keeps its speed where there is no hazard, and slows down for the hazard before it appears. A model can also pass by driving conservatively: it slows near large vehicles whether or not a hazard is present, as TFv6 does beside the bus, or it always drives slowly, as SimLingo does, and is then slow enough to stop once the hazard appears. All of these avoid the hazard. A function-oriented benchmark asks only whether the hazard was avoided, so it gives all of them the same score, and a high score may rest on conservative driving as much as on intelligence. Ability-oriented testing asks how the hazard was avoided, with the goal that a scenario is passed only by driving with intelligence. Our scenarios do not yet reach this goal. For this reason, the pass rates reported here are not yet a measure of the ability. This preliminary experiment shows that strong performance on an established driving benchmark does not imply the underlying intelligence, and the two models that we tested here largely lack the ability to understand a situation beyond what is visible and to infer the intentions of other road users.

\subsection{MGI in General-Purpose AI}
\label{sec:track2}

\begin{figure}[t]
  \centering
  \includegraphics[width=\linewidth]{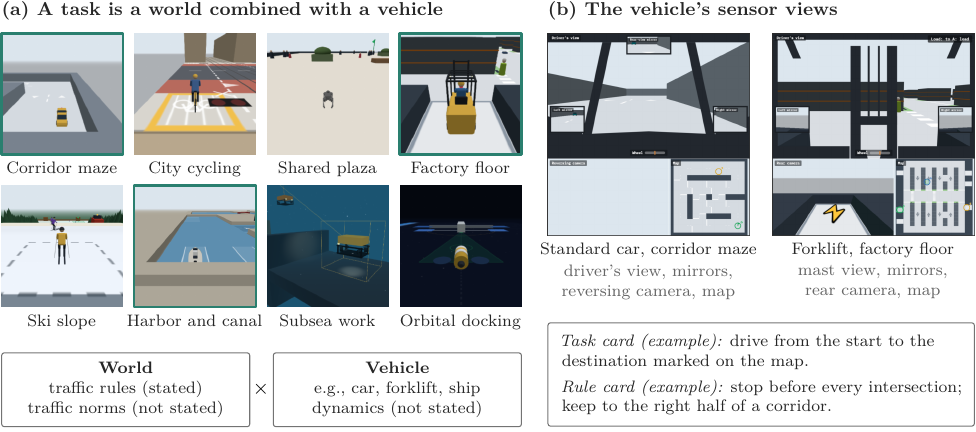}
  \caption{The MGI task set. (a) A task combines a world with a vehicle; eight of the environments are shown, and the three tested in this paper are outlined. (b) What the agent is given: the sensor views of its vehicle (two examples), a task card that describes the task, and, in the interactive test, a rule card that states the traffic rules.}
  \label{fig:tasks}
\end{figure}

For general-purpose AI agents, we build the learning efficiency test of Section~\ref{sec:observe} in simulation (Figure~\ref{fig:tasks}). The task has the same form in every environment: the agent drives the vehicle from a starting point to a destination, safely and within a time limit. The goal and the traffic rules are stated. The dynamics of the vehicle and the behavior of the other agents are not described and have to be learned through interaction.

\subsubsection{MGI Evaluated by Skill-Acquisition Efficiency}

Each task is defined by a world and a vehicle. The vehicle is the embodiment and has its own dynamics and sensors. The world is the environment and comprises a physical layout, the other agents present, the traffic rules that apply, and traffic norms, meaning the typical behavior of the other agents, which may for example be ordinary, aggressive, or erratic. The route and the trajectory are not given and have to be planned by the agent.

The environments are based on mobility tasks of practical relevance. The task set currently contains 11 environments: a corridor maze, city cycling, a shared plaza, a factory floor, a construction site, a ski slope, a harbor and canal, a sailing regatta, subsea work, urban airspace, and orbital docking. These environments include 46 types of vehicle, and the combinations of worlds and vehicles yield 781 tasks. The task set is evolving, and more environments and vehicles will be added.

\begin{figure}[t]
  \centering
  \includegraphics[width=\linewidth]{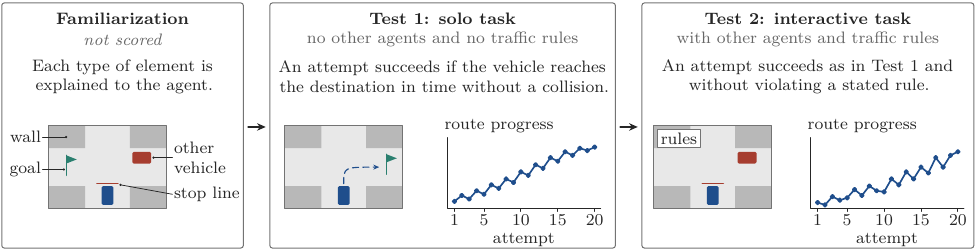}
  \caption{Protocol of a task: a familiarization phase followed by two tests. The practice curves shown are illustrative.}
  \label{fig:protocol}
\end{figure}

Each task consists of a familiarization phase followed by two tests (Figure~\ref{fig:protocol}).

\emph{Familiarization.} The familiarization phase helps the agent to become familiar with the simulation and to recognize what the rendered elements represent. The vehicle first drives automatically and stops at each type of element, such as a wall, another vehicle, a stop line, or the goal, while the element is explained. The agent is then asked to identify highlighted elements, and testing begins only after all of them have been identified correctly. This phase is not scored.

\emph{Test 1: solo task.} The agent performs the task in the world without other agents and without traffic rules. The test therefore concerns adaptation to the vehicle and to the layout of the environment. An attempt succeeds if the vehicle reaches the destination within the time limit without a collision.

\emph{Test 2: interactive task.} The agent performs the task in the presence of other agents, and the traffic rules and the traffic norms of the world apply. An attempt succeeds if the vehicle reaches the destination within the time limit with zero violations, where a violation is any collision or any breach of a stated rule.

The interactive test becomes available only after the solo test has been passed. A test consists of up to 20 attempts, each on a new map, and is passed when two of the three most recent attempts have succeeded. Each attempt is described by its route progress, the fraction of the route completed before the first collision or rule violation.

The measure is the practice cost of each test, defined as the number of attempts used up to the point at which the test is passed. The solo practice cost reflects adaptation to a new vehicle and a new layout. The interactive practice cost reflects adaptation to the other agents and to the rules and norms that govern them, for an agent that can already operate the vehicle.

The solo test and the interactive test draw on different abilities among the candidates proposed in Section~\ref{sec:observe}. The solo task requires the agent to learn the dynamics of an unfamiliar vehicle from the consequences of its own actions (kinesthetic and psychomotor abilities), to relate the navigation map to the view from the vehicle and plan a route (spatial navigation), to estimate distances and clearances from the sensor views (perceptual processing), and to predict its own motion, for example its stopping distance (intuitive physics). The interactive task additionally requires predicting the actions and arrival times of other agents (agent understanding and intuitive physics), applying the stated rules in situations that differ from attempt to attempt, and inferring unstated traffic norms from observation (fluid reasoning). Both tests also depend on how well the agent retains the experience of earlier attempts and draws conclusions from it (fluid reasoning). A practice cost reflects all of these abilities jointly.

In this paper, we report results on three of these tasks: a standard car in a corridor maze, a forklift on a factory floor, and a ship in a harbor. We choose these three because their vehicles differ in how demanding their dynamics are to master. The forklift steers with its rear wheels, so its tail swings outward in a turn. The ship is long and heavy: its engine takes several seconds to take effect, its rudder acts only while water flows past it, and the current in the harbor moves the ship even when no control is applied. The remaining tasks are left to future studies.

\subsubsection{General-Purpose Agents under MGI Evaluation}

We test three agent systems in this study: Claude Opus~5.5 and Claude Fable~5.2, both run in Claude Code in headless mode (versions 2.1.326 and 2.1.334), and GPT-6.2 Astra (\texttt{gpt-6.2-astra}) run in the Codex command-line agent (version 0.169.0); all use medium reasoning effort. In the following, we refer to them as Opus, Fable, and Astra. The built-in tools of the framework are disabled, the working directory is empty, and memory across sessions is turned off. A test runs as one continuous session, and the agent framework compacts the context automatically when it grows long, so what an agent carries from one attempt to the next is what remains in its context and in its own notes. No limit is placed on tokens or on decision time.

\begin{figure}[t]
  \centering
  \includegraphics[width=\linewidth]{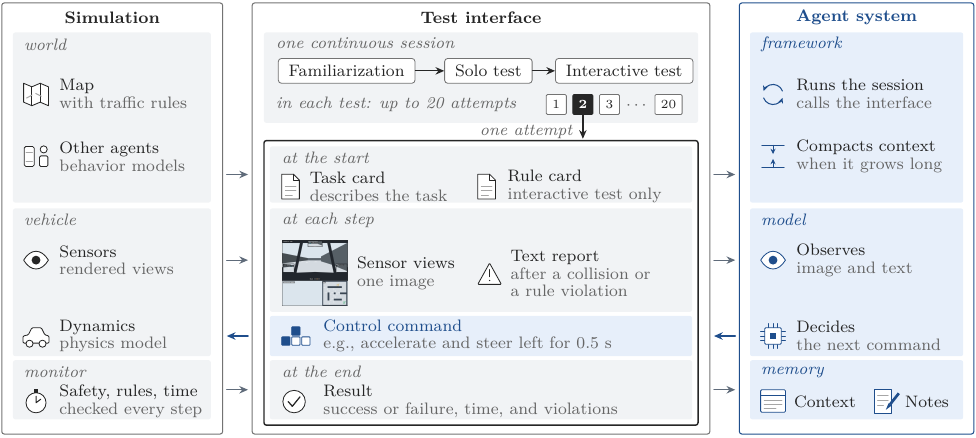}
  \caption{Test setup for an agent system.}
  \label{fig:interface}
\end{figure}

An AI agent acts through a test interface (Figure~\ref{fig:interface}). The interface runs a task as one continuous session and leads the agent through the familiarization phase, the solo test, and the interactive test, one attempt after another. At the start of each attempt, it provides the task card and, in the interactive test, the rule card. At each step, it sends the agent an image of the current sensor views of the vehicle (Figure~\ref{fig:tasks}b), together with a short text report if a collision or a rule violation has occurred, and the agent returns a control command, which the interface executes before sending the next image. A command holds a combination of controls for 0.5~s of simulated time by default, or for 0.1, 0.25, or 1~s if the agent chooses so, and the next image shows the state at the end of this period. The agent thus receives one image per command, every 0.5~s of simulated time by default. At the end of an attempt, the interface reports the result, that is, whether the attempt succeeded, the time taken, and the collisions and rule violations that occurred, and then starts the next attempt. The interface stores no information on behalf of the agent, so what is retained and how experience is consolidated across attempts are determined within the agent system.

We run the tests in two modes, paused and real-time, which differ in what the simulation does while the agent decides. In paused mode, the simulation waits while the agent decides. This removes the demand on the model's reaction speed, so the results indicate the performance of the agent when decision time is not a constraint. In real-time mode, the simulation continues to run while the agent decides, with no control applied. The maze task is run in both modes, and the other two tasks in paused mode. Each task is run three times with each agent, and the three runs use the same set of maps in three different orders.

\subsubsection{Results}

\begin{table}[t]
  \centering
  \small
  \caption{Results on three tasks, with three runs per agent for each task and mode. An entry gives the number of runs in which the test was passed out of the runs in which it was opened, with the attempts at which it was passed in parentheses; n/o means that the interactive test was not opened.}
  \label{tab:arcmgi}
  \begin{tabularx}{\linewidth}{@{}Xcccccc@{}}
    \toprule
     & \multicolumn{2}{c}{Claude Opus~5.5} & \multicolumn{2}{c}{GPT-6.2 Astra} & \multicolumn{2}{c}{Claude Fable~5.2} \\
    \cmidrule(lr){2-3}\cmidrule(lr){4-5}\cmidrule(l){6-7}
    Task & Solo & Interactive & Solo & Interactive & Solo & Interactive \\
    \midrule
    Corridor maze, standard car & 2/3 (9, 17) & 0/2 & 3/3 (2, 3, 5) & 3/3 (5, 8, 9) & 3/3 (4, 5, 6) & 1/3 (11) \\
    Corridor maze, standard car, real time & 0/3 & n/o & 0/3 & n/o & 0/3 & n/o \\
    Factory floor, forklift & 0/3 & n/o & 3/3 (8, 12, 13) & 1/3 (16) & 0/3 & n/o \\
    Harbor and canal, ship & 0/3 & n/o & 0/3 & n/o & 0/3 & n/o \\
    \bottomrule
  \end{tabularx}
\end{table}

\begin{figure}[t]
  \centering
  \includegraphics[width=\linewidth]{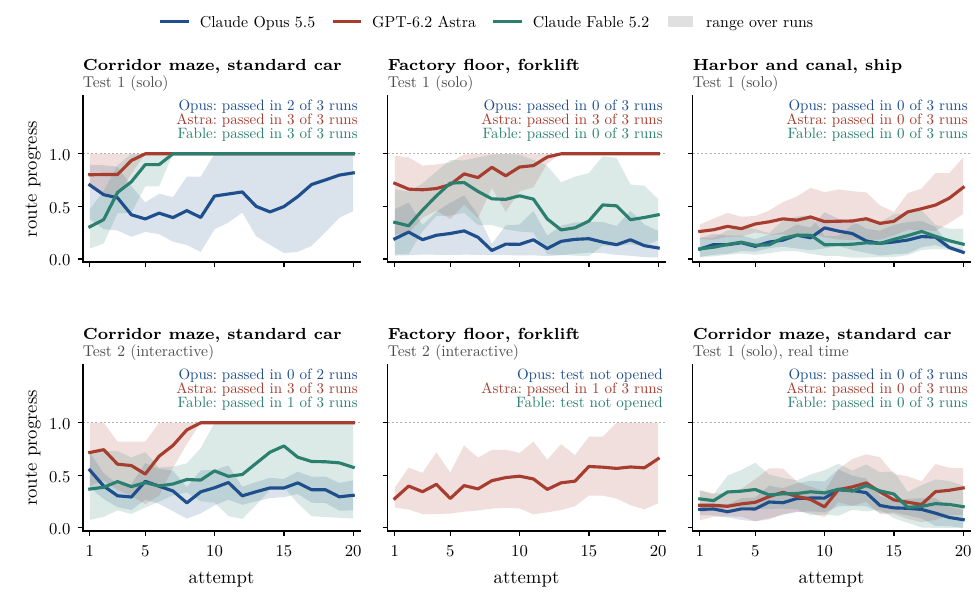}
  \caption{Practice curves of the three agents. A line is the mean over the three runs of an agent and the band is their range, both smoothed with a moving average over three attempts. After a run has passed the test, its remaining attempts are counted as 1.}
  \label{fig:results}
\end{figure}

Table~\ref{tab:arcmgi} and Figure~\ref{fig:results} give the results. In the solo test, the outcome depends on the vehicle. With the car, all three agents acquired the skill: Astra and Fable passed in every run, and Opus in two of three. With the forklift, only Astra passed. With the ship, no agent passed, although the route progress of Astra rose over the attempts. The interactive test was passed less often than the solo test, and a large share of the failed attempts were violations of a stated rule, such as entering an intersection without the required stop. In real-time mode, no agent completed a single attempt with the car, although all three had acquired the skill in the same environment in paused mode.

As an informal reference, members of the author team tried the same tasks. This was not a formal controlled experiment with human participants. The testers controlled the vehicle in real time, with the simulation clock aligned with the real clock, which corresponds to the real-time mode of the test for agents. With the car and the forklift, a tester who drove patiently could usually complete the task at the first attempt. With the ship, the outcomes diverged, and some testers passed while others did not: the ship has large inertia and handles very differently from a car, which makes it hard to master for people as well.

From this experiment, we found that a general-purpose agent can acquire a new mobility skill from practice, and that this capacity is still limited. Without training specific to these tasks, Astra learned within 2 to 13 attempts to control a car and a forklift whose dynamics were not stated, and with the car it also learned to drive among other agents under the stated rules. This is evidence that part of the capacity that MGI describes may already be present in current frontier AI systems. The limits of this capacity follow the demands of the task. Acquisition became slower and then failed as the dynamics of the vehicle became harder to master, from the car to the forklift to the ship, and it succeeded less often once other agents and traffic rules were added. In these failures we also found that the agent sometimes knew what to do: the notes that Opus wrote during the ship task recorded that the ship responds to the rudder with a delay and that the rudder has to be reversed early, yet its control of the ship did not change accordingly. Finally, no agent succeeded in real-time mode, in which the simulation does not wait for its decisions. These general-purpose agents are not designed to respond in real time, so this result is expected. But a mobility task takes place in a world that does not wait for a decision, and therefore a test of MGI should ultimately run in real time.

\section{Discussion}
\label{sec:outlook}

In this work, we introduce and explore \textit{mobility general intelligence} as a form of foundational intelligence potentially shared across all individual mobile agents. Advancing MGI may offer a pathway toward fundamentally addressing the curse of rarity~\cite{liu2024rarity} and the safety–scalability dilemma ~\cite{liu2026perspective} that have long challenged mobility AI systems, particularly in autonomous driving. We provide a conceptual definition of MGI and build intuition about its potential limitations in existing mobility AI systems by examining the failures of state-of-the-art models in seemingly simple scenarios and tasks. 
Furthermore, we conduct preliminary evaluations of autonomous driving models and general-purpose AI models from the perspectives of foundational cognitive abilities and skill-acquisition efficiency, respectively. These evaluations reveal aspects of model capabilities that are not readily captured by conventional evaluations based on task success rates. While not yet comprehensive, they offer a new perspective on measuring and understanding model capabilities, hopefully providing insights into the future development of MGI.

We wish to share several insights gained from our conceptual exploration of MGI. First, from an evaluation perspective, assessing intelligence itself without directly relying on functional success rates remains highly challenging, and the design of evaluation settings for a single mobility AI model may be inherently subjective. Deriving test scenarios from cognitive abilities for autonomous driving models, and measuring the efficiency with which general-purpose AI models acquire new skills across tasks and embodiments, represent our initial efforts to address this challenge. While our exploration is limited, developing more effective approaches for intelligence evaluation is critical to the future development of foundational mobility intelligence and deserves further investigation.

Second, regarding the development of MGI, we were particularly surprised by the remarkable progress of recent VLMs, such as GPT-6.2 Astra and Claude Fable~5.2. In our experiments, these models acquired basic mobility skills, such as driving a car and, for GPT-6.2 Astra, a forklift, within a few attempts, prompting us to design increasingly challenging tasks to distinguish their capabilities. This contrasts sharply with our observations of earlier models in 2024 and 2025, which exhibited rather limited capabilities in driving tasks~\cite{qiao2025lightemma}. These observations indeed challenge the prevailing paradigm of developing mobility AI through data collection and training tailored to specific embodiments and tasks, suggesting that exploring a more general and foundational form of intelligence, i.e., MGI, holds significant potential for addressing the limited adaptability and persistent long-tail challenges of existing mobility AI systems.

\bibliographystyle{unsrtnat}
\bibliography{references}

\end{document}